\pdfoutput=1
\documentclass[fleqn,10pt,twocolumn]{wlscirep}
\usepackage[T1]{fontenc}
\usepackage{bm,array,multirow}
\usepackage{subcaption}
\usepackage{xurl}
\usepackage{flushend}
\titleformat{\subsection}{\sffamily\bfseries\raggedright}{\thesubsection}{0.5em}{#1}[]

\hypersetup{pdftitle={Unified video compression for human and machine vision},
  pdfauthor={Ruoke Yan, Yixin Gao, Fangqiu Yi, Yuanrong Wang, Jin Shang, Jiawei Shao, Chi Zhang, Xuelong Li}}
\title{Unified video compression for human and machine~vision}
\DeclareRobustCommand{\CorrespondenceEmail}{%
  \href{mailto:xuelong_li@ieee.org}{\color{black}\fontencoding{T1}\selectfont xuelong\_li@ieee.org}}
\author[]{Ruoke~Yan}
\author[]{Yixin~Gao}
\author[]{Fangqiu~Yi}
\author[]{Yuanrong~Wang}
\author[]{Jin~Shang}
\author[]{Jiawei~Shao}
\author[]{Chi~Zhang}
\author[]{Xuelong~Li}
\affil[]{Institute of Artificial Intelligence (TeleAI), China Telecom, Shanghai, China}
\affil[]{Corresponding author: Xuelong~Li (\CorrespondenceEmail)}

\begin{abstract}
The same video is often viewed by humans and analyzed by machines. However, existing systems typically reconstruct images from compressed video before extracting visual features for machine understanding, introducing additional computation and latency. Here we show that compressed representations learned for video reconstruction retain rich semantic information even at ultra-low bitrates. Building on this finding, we present a unified video compression framework in which video understanding and reconstruction share the same spatial anchors. An adapted vision--language model answers questions directly from the compressed features of these anchors without first reconstructing images. The video is reconstructed by a single-step diffusion model that combines the same anchors with a compact representation of the changes between them. Across four video question-answering benchmarks, our method achieved accuracy within one percentage point of that of the original model operating on uncompressed frames. Across three video reconstruction datasets, it reduced bitrate by 97.2--98.6\% relative to High Efficiency Video Coding (HEVC) at matched perceptual quality as measured by LPIPS-Alex. A single encoding can thus support both accurate video understanding and high-quality reconstruction at low bitrates.
\end{abstract}
\begin{document}

\maketitle

\thispagestyle{empty}
\widowpenalty=10000
\clubpenalty=10000
\raggedbottom
\section*{Introduction}

For decades, video compression has aimed to maximize perceptual quality for human viewers at a given bitrate~\cite{sullivan2012hevc,bross2021vvc,lu2019dvc,li2021dcvc}. With the rise of multimodal artificial intelligence, machines increasingly analyze the same footage that people watch~\cite{fu2025videomme}. In robotics, remote monitoring and emergency response, a machine may need to recognize an event as it unfolds, whereas people may later examine the scene in detail. Encoding the same visual information twice can waste bandwidth. Reconstructing frames before machine analysis adds computation and latency. Can a single encoding support both high-quality reconstruction for human viewers and accurate video understanding by machines at ultra-low bitrates?

Conventional video coding standards and neural codecs exploit spatial and temporal redundancy to reduce the bitrate required for reconstruction~\cite{sullivan2012hevc,bross2021vvc,lu2019dvc,li2021dcvc,yuan2026pic,li2024positive,zhang2025variationalnoise}. Generative codecs use learned priors to synthesize fine visual details, further improving perceptual quality at low bitrates~\cite{xue2025onedc,zheng2026gvc1d,mao2026gnvcvd,chen2026gvc}. With these codecs, vision--language models typically extract visual features from reconstructed images. Some video codecs allow machines to analyze compressed features directly~\cite{huang2025hmfvc,sheng2024vnvc,xu2026tfgc}. In scalable video coding, for example, a base layer can support object detection while an enhancement layer supplies the additional detail needed for human viewing~\cite{hadizadeh2024scalable}. When the task is known in advance, the encoder can prioritize the visual cues needed for detection or tracking~\cite{ge2024taskaware}. For general video understanding, however, the questions people will ask are often unknown when the video is encoded. Emergency responders may initially use dashcam footage to identify the type of accident. Investigators may later use the same footage to trace the paths of the vehicles or determine whether a pedestrian had entered the crosswalk before a car began to turn.

A codec trained to reconstruct a scene must preserve information about the appearance and spatial arrangement of objects, regardless of which details will later matter. We therefore asked whether the visual representations learned to reconstruct video for human viewers could also support general video understanding by machines. Here we show that even at very low bitrates, these representations retain rich semantic information. Before the decoder synthesizes any images, an adapted vision--language model can draw directly on this information to interpret and reason about the events in a video.

\begin{figure*}[!t]
  \centering
  \includegraphics[width=\linewidth]{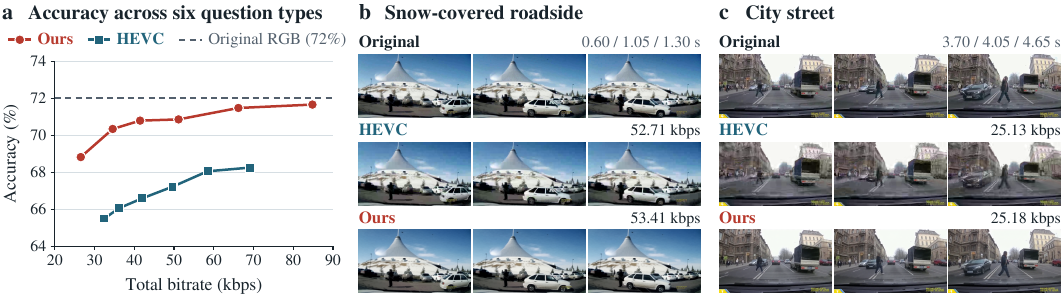}
  \caption{\textbf{Video question answering and reconstruction on \mbox{VRU-Accident}.} Panel~\textbf{a} shows mean accuracy across six question types against the total bitrate for both tasks. The dashed line marks the original model's accuracy on source frames. Source frames and reconstructions show a snow-covered roadside~(\textbf{b}) and a city street~(\textbf{c}).}
  \label{fig:vru_joint}
\end{figure*}

Building on this finding, we developed a unified video compression framework in which spatial anchors capture the appearance and layout of a scene at different points in time. These anchors provide a shared visual representation for video understanding and reconstruction. Through a learned semantic interface, the vision--language model can answer questions about the content of a video directly from the compressed features of its spatial anchors. The same anchors serve as visual references for reconstruction, allowing the encoder to devote the remaining bits to describing how the scene changes between successive anchors. A generative model combines this information with the anchors to reconstruct the intervening frames with fine spatial detail and coherent motion. Once the video is encoded, the sender can select which information to transmit according to the available bandwidth and the needs of human viewers and machines. A single encoding thus supports both accurate video understanding and high-quality reconstruction at ultra-low bitrates.

\section*{Results}

To evaluate how well a single encoding supports both machine understanding and human viewing, we measured video question-answering accuracy and the spatial and temporal fidelity of reconstructed videos across a range of bitrates. All runtime and memory measurements were conducted on one NVIDIA H100 80\,GB GPU.

\subsection*{Joint evaluation of video understanding and reconstruction}

We first illustrate how a single encoding serves both purposes in traffic accident analysis (Figure~\ref{fig:vru_joint}). A machine can identify the type of accident from dashcam footage, while emergency responders can review the same footage to see how the accident unfolded.

We evaluated video understanding and reconstruction on \mbox{VRU-Accident}~\cite{kim2025vru}. Each clip came with six questions covering weather and lighting, location, road type, accident type, cause and prevention. To test whether the compressed spatial anchors retained enough semantic information to answer these questions, we paired the adapted visual encoder with the original language model at inference and supplied no scene text. We compared our method with HEVC~\cite{sullivan2012hevc} at similar total bitrates for the two tasks, counting shared bits once.

At a total bitrate of 34.57\,kbps, our receiver answered 70.33\% of the 6,000 questions correctly without reconstructing any images. Its accuracy exceeded that of the original model on HEVC-decoded frames at a similar bitrate and approached that on the source frames (Figure~\ref{fig:vru_joint}a). Using the same spatial anchors, our receiver reconstructed the videos with a mean deep image structure and texture similarity (DISTS) score~\cite{ding2022dists} less than half that of HEVC. In the two examples, our reconstructions showed less blocking in the sky and clearer pedestrian outlines and lane markings (Figure~\ref{fig:vru_joint}b,c).

\begin{figure*}[!t]
  \centering
\includegraphics[width=\linewidth]{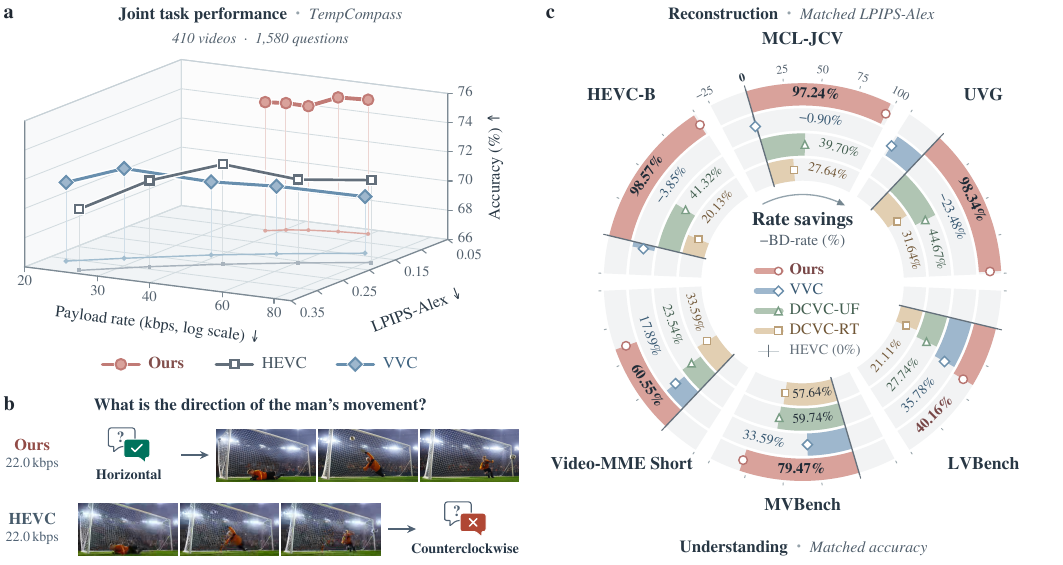}
  \caption{\textbf{Video understanding and reconstruction at low bitrates.} Panel~\textbf{a} shows question-answering accuracy and LPIPS-Alex as functions of total bitrate on \mbox{TempCompass}. The goalkeeper example~(\textbf{b}) pairs reconstructed frames with answers about the direction of motion. Clockwise arcs show bitrate savings for reconstruction and question answering~(\textbf{c}).}
  \label{fig:joint_task_results}
  \vspace{-\baselineskip}
\end{figure*}

\begin{figure*}[!t]
  \centering
  \includegraphics[width=\linewidth]{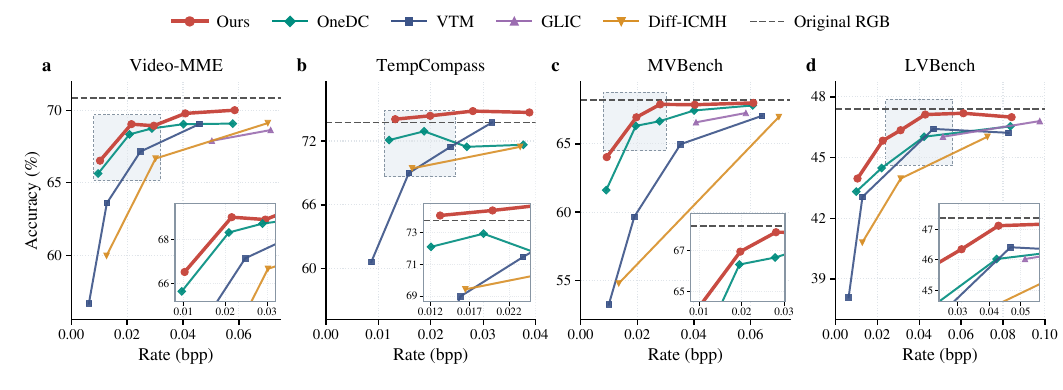}
  \caption{\textbf{Video question answering across bitrates.} Curves show accuracy on Video-MME~(\textbf{a}, all durations), \mbox{TempCompass}~(\textbf{b}), MVBench~(\textbf{c}) and LVBench~(\textbf{d}). Rates include anchor and text bits per sampled keyframe pixel. Dashed lines mark accuracy on the original frames.}
  \label{fig:understanding_main}
\end{figure*}

These results show that adapting the visual features enables the original language model to answer questions directly from the semantic information preserved in compressed spatial anchors. To improve accuracy further, we used the language model's low-rank adaptation (LoRA) weights, trained jointly with the visual interface, and transmitted scene text extracted from the source frames (Figures~\ref{fig:joint_task_results} and~\ref{fig:understanding_main}).

We next evaluated both tasks on \mbox{TempCompass}~\cite{liu2024tempcompass}, which covers everyday activities, sports and natural scenes (Figure~\ref{fig:joint_task_results}a). Across the range tested, our method achieved higher question-answering accuracy and better reconstruction quality than HEVC and Versatile Video Coding (VVC)~\cite{bross2021vvc} at comparable bitrates. Even at our lowest total bitrate (37.3\,kbps), accuracy reached 74.81\%, exceeding the best result for either codec in the plotted range. As the bitrate increased, accuracy remained high and reconstruction quality improved, with mean LPIPS-Alex~\cite{zhang2018lpips} falling from 0.104 to 0.067.

In the goalkeeper example (Figure~\ref{fig:joint_task_results}b), the mesh of the goal net and the goalkeeper's outline were clearer in our reconstruction than in the HEVC reconstruction at the same bitrate. In a separate test at the same compression setting, our receiver correctly identified the goalkeeper's motion as horizontal, whereas the model given HEVC-decoded frames predicted counterclockwise motion.

\begin{figure*}[!t]
  \centering
  \includegraphics[width=\linewidth]{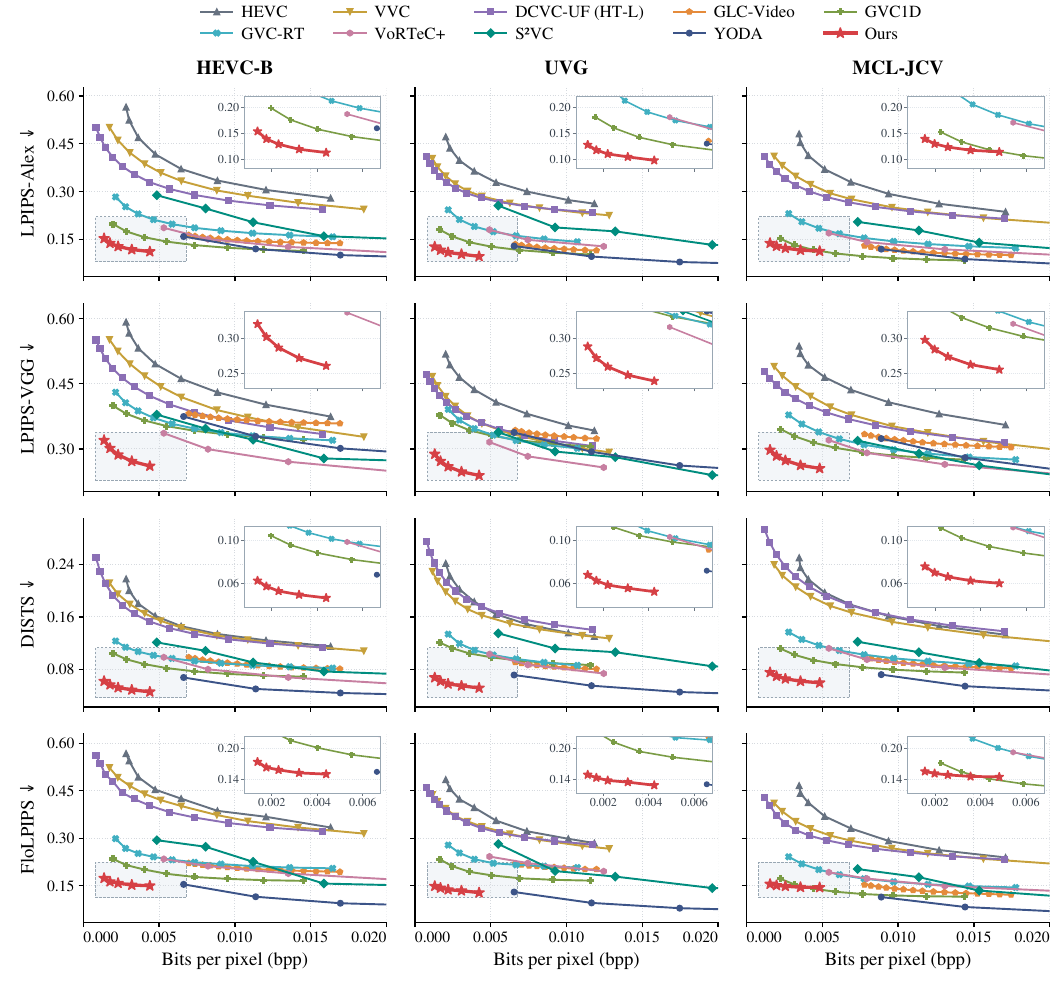}
  \caption{\textbf{Video reconstruction quality.} Columns show HEVC-B, UVG and MCL-JCV from left to right. We evaluated single-step reconstruction on full sequences at $1920\times1080$ and the original frame rate. Lower LPIPS-Alex, LPIPS-VGG, DISTS and FloLPIPS scores indicate less distortion. Insets enlarge the shaded regions.}
  \label{fig:reconstruction_rd}
\end{figure*}

To quantify bitrate savings at matched question-answering accuracy or reconstruction quality, we calculated the Bj{\o}ntegaard delta rate (BD-rate)~\cite{herglotz2024bible} for each codec across six benchmarks, using HEVC as the common reference (Figure~\ref{fig:joint_task_results}c).

At matched question-answering accuracy, our method reduced bitrate relative to independently encoded HEVC keyframes by 60.5\% on Video-MME Short, 79.5\% on MVBench and 40.2\% on LVBench. At matched perceptual quality as measured by LPIPS-Alex, bitrate savings for video reconstruction ranged from 97.2\% to 98.6\% on HEVC-B, MCL-JCV~\cite{wang2016mcljcv} and UVG~\cite{mercat2020uvg}. On all six benchmarks, bitrate savings relative to HEVC were greater for our method than for VVC, DCVC-UF~\cite{li2026dcvcuf} or DCVC-RT~\cite{jia2025dcvcrt}.

\begin{figure*}[!t]
  \centering
  \includegraphics[width=\linewidth]{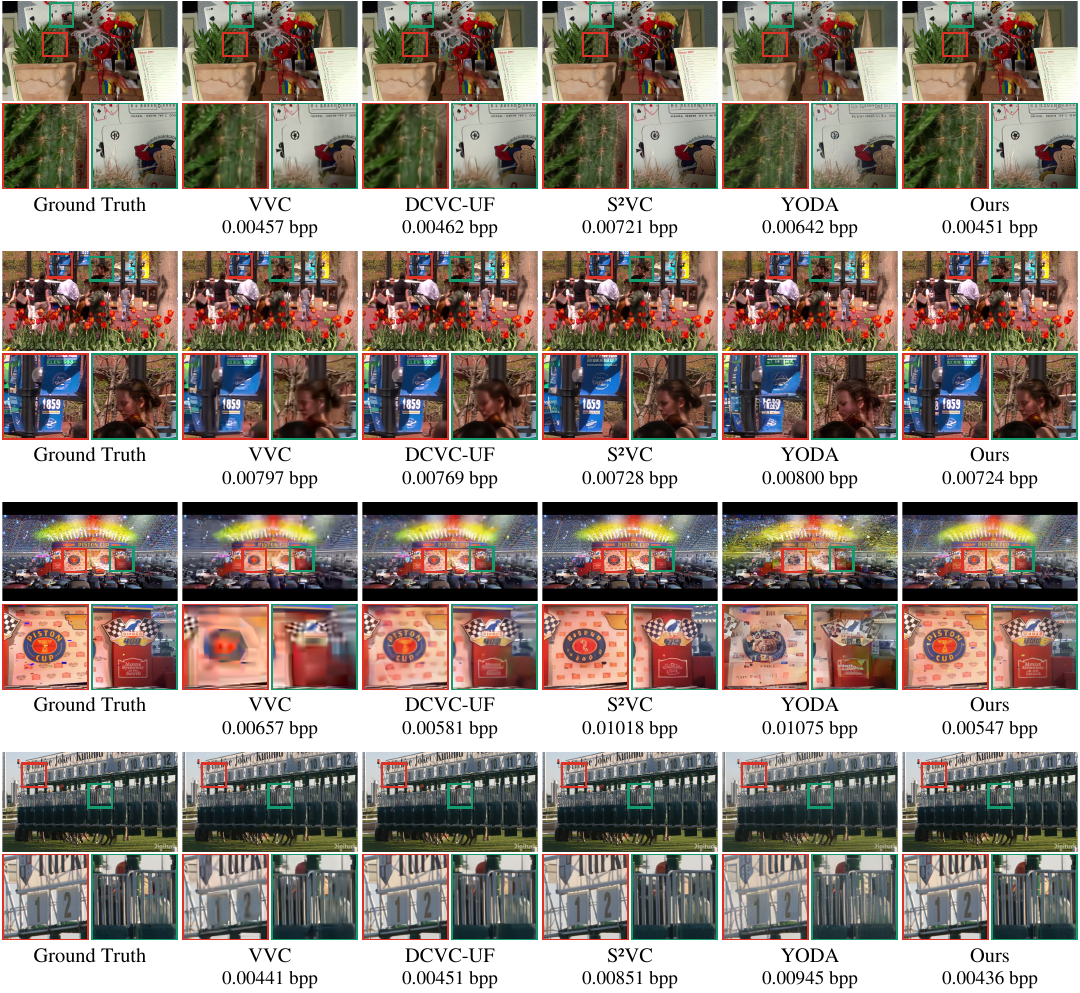}
  \caption{\textbf{Fine detail in reconstructed frames.} Red and green boxes mark corresponding $256\times256$ regions in non-anchor frames. From top to bottom, the enlargements show cactus spines and a playing card in Cactus (HEVC-B), numerals and a face in videoSRC09 (MCL-JCV), emblem lettering and checkered flags in videoSRC25 (MCL-JCV) and numbered starting gates in ReadySetGo (UVG). Bitrates refer to the full sequences.}
  \label{fig:reconstruction_visual}
\end{figure*}

\subsection*{Video understanding}

We evaluated the video understanding performance of our approach across bitrates on four benchmarks covering distinct temporal granularities: multi-duration comprehension on Video-MME~\cite{fu2025videomme}, fine-grained temporal perception on \mbox{TempCompass}~\cite{liu2024tempcompass}, multi-category action understanding on MVBench~\cite{li2024mvbench} and long-horizon comprehension on LVBench~\cite{wang2025lvbench} (Figure~\ref{fig:understanding_main}). We compared our system with state-of-the-art codecs, including the VVC reference software VTM~\cite{bross2021vvc}, GLIC~\cite{chen2026adaptive}, OneDC~\cite{xue2025onedc} and Diff-ICMH~\cite{feng2025difficmh}. Whereas these baselines decoded compressed spatial anchors into RGB frames for the vision--language model, our receiver reasoned directly from intermediate compressed anchor features, avoiding costly pixel decoding.

\begin{table*}[t]
\centering
\begin{minipage}[t]{\columnwidth}
\centering\footnotesize
\setlength{\tabcolsep}{2.5pt}
\renewcommand{\arraystretch}{1.05}
\begin{tabular*}{\columnwidth}[t]{@{\extracolsep{\fill}}lrrr@{}}
\toprule
Ending-anchor extraction & BD-DISTS & BD-LPIPS-Alex & BD-FloLPIPS \\
\midrule
Temporally downsampled & $+0.0149$ & $+0.0351$ & $+0.0853$ \\
\addlinespace[4pt]
Single-frame (ours) & -- & -- & -- \\
\bottomrule
\end{tabular*}
\caption{\textbf{Effect of ending-anchor feature extraction on HEVC-B.} BD-DISTS, BD-LPIPS-Alex and BD-FloLPIPS (positive values indicate higher distortion than independent single-frame extraction at matched bitrates) are evaluated across five bitrates prior to joint frame-level fine-tuning.}
\label{tab:anchor_extraction}
\end{minipage}\hfill
\begin{minipage}[t]{\columnwidth}
\centering\footnotesize
\setlength{\tabcolsep}{2.5pt}
\renewcommand{\arraystretch}{1.05}
\begin{tabular*}{\columnwidth}[t]{@{\extracolsep{\fill}}lrrrr@{}}
\toprule
Denoising steps & BD-DISTS & BD-LPIPS-Alex & BD-FloLPIPS & FPS \\
\midrule
50 & $+0.0234$ & $+0.0617$ & $+0.0758$ & 0.58 \\
3 & $-0.0007$ & $-0.0009$ & $-0.0024$ & 4.66 \\
1 (ours) & -- & -- & -- & 6.61 \\
\bottomrule
\end{tabular*}
\caption{\textbf{Comparison of denoising steps on HEVC-B.} BD-DISTS, BD-LPIPS-Alex and BD-FloLPIPS (positive values indicate higher distortion than single-step denoising at matched bitrates) are evaluated across five bitrates. We measured decoding speed for one and three steps and estimated it for 50 steps.}
\label{tab:denoising_steps}
\end{minipage}
\end{table*}

Across all four benchmarks, our method consistently outperformed these representative codecs, with especially clear advantages in the ultra-low-bitrate regime (Figure~\ref{fig:understanding_main}a--d). In particular, compared with OneDC, which shares the same feature extraction backbone, our receiver achieved higher accuracy across bitrates while supporting faster inference through direct feature-domain input. This shows that our system effectively utilizes the semantic information preserved in compressed spatial-anchor features. Furthermore, on \mbox{TempCompass}, MVBench and LVBench, our method achieved understanding accuracy comparable to or higher than that on uncompressed original frames even below 0.05\,bpp, demonstrating the high efficiency and practical utility of our approach across diverse video understanding tasks.

\subsection*{Video reconstruction}

We benchmarked video reconstruction on HEVC-B~\cite{sullivan2012hevc}, UVG~\cite{mercat2020uvg} and MCL-JCV~\cite{wang2016mcljcv} against traditional coding standards~\cite{sullivan2012hevc,bross2021vvc}, the neural video codec DCVC-UF~\cite{li2026dcvcuf} and recent generative video codecs~\cite{qi2025glcvideo,zheng2026gvc1d,dang2026gvcrt,xia2026vortec,xue2026s2vc,li2026yoda} (Figure~\ref{fig:reconstruction_rd}). At ultra-low bitrates, our approach achieves state-of-the-art perceptual quality across all three datasets, with particularly strong advantages in DISTS~\cite{ding2022dists}. Unlike LPIPS~\cite{zhang2018lpips}, which is sensitive to local feature misalignment in synthesized textures, DISTS jointly measures structural and textural similarity and correlates more closely with human subjective perception on compressed visual content~\cite{ding2021comparison,li2021qalic,li2025cmcbench}. Our method also achieves state-of-the-art FloLPIPS~\cite{danier2022flolpips} performance at ultra-low bitrates, showing that it maintains strong temporal consistency while preserving spatial perceptual quality.

Our method used fewer bits than all four baselines in each sequence (Figure~\ref{fig:reconstruction_visual}). It resolved individual spines in Cactus and preserved the numerals on the sign in videoSRC09. In videoSRC25, the large letters around the emblem remained legible, although some smaller text was distorted.

\subsection*{Understanding ablations}

\begingroup\widowpenalty=10000
We first examined how the extent of visual fine-tuning affected video understanding on Video-MME Short. To adapt the visual encoder to compressed features while preserving its pretrained alignment with the language model, we fine-tuned only the first 18 of its 27 blocks. Compared with fine-tuning all blocks and the token merger, this approach reduced the number of trainable visual parameters by 38.4\% and increased mean question-answering accuracy from 81.29\% to 82.47\%.\par\endgroup

We used LoRA to help the language model draw more effectively on the semantic information in compressed visual features when reasoning about events in a video. At ultra-low bitrates, compression can obscure the fine details needed to read text in a scene. We therefore extracted scene text from the source frames and transmitted it alongside the spatial anchors.

\begingroup\clubpenalty=10000
With the visual encoder held fixed, the original language model achieved a mean accuracy of 81.47\% without scene text. Accuracy rose to 81.80\% with LoRA alone and to 81.76\% with scene text alone. Combining the two yielded the highest mean accuracy (82.47\%). The gain was particularly pronounced for text recognition questions, with accuracy rising from 82.81\% to 87.37\%.\par\endgroup

\subsection*{Reconstruction ablations}

We ablated ending-anchor feature extraction and the number of denoising steps on HEVC-B. In the 3D video variational autoencoder (VAE), the initial frame of a segment is encoded directly, whereas subsequent frames undergo temporal downsampling. To extract latent features from the decoded ending anchor, we therefore compared repeating the frame along time for temporal downsampling with encoding it independently as a single frame. In Table~\ref{tab:anchor_extraction}, temporally downsampled extraction markedly degraded both spatial perceptual quality and temporal consistency relative to independent single-frame extraction. This indicates that repeating the ending anchor for temporal downsampling distorts its latent representation, whereas independent single-frame extraction preserves a clean boundary representation for segment reconstruction.

\begin{figure*}[!t]
  \centering
  \includegraphics[width=\linewidth]{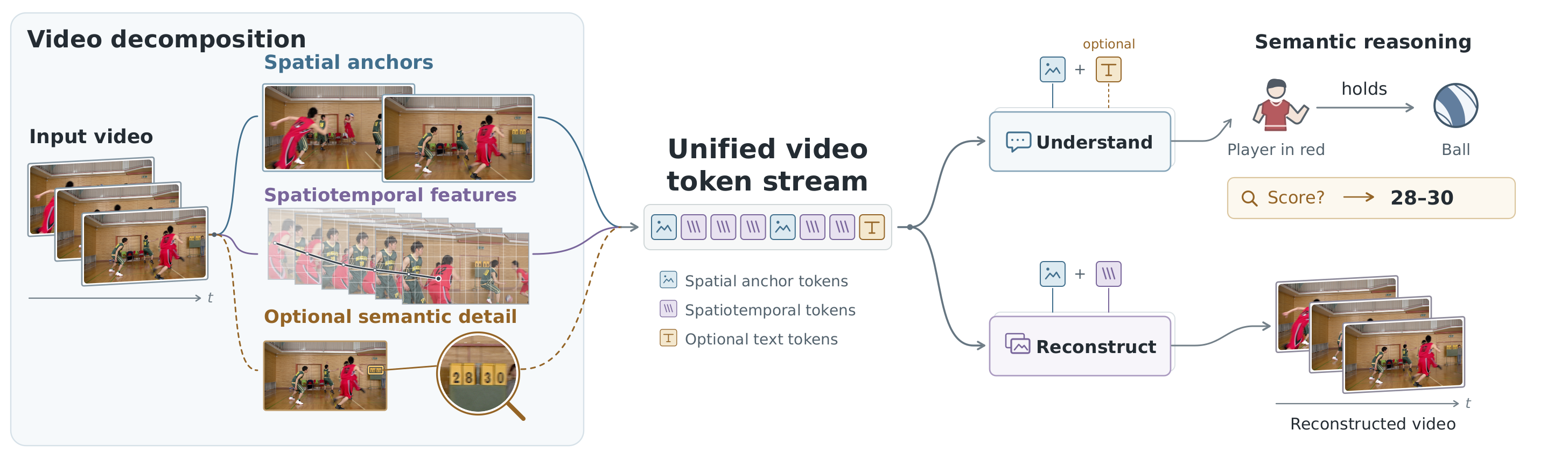}
  \caption{\textbf{Overview of our proposed unified video compression framework.} Each anchor is transmitted once. The receiver uses anchor features and optional text to answer questions before RGB synthesis. It reuses the anchors with spatiotemporal tokens for reconstruction.}
  \label{fig:overview_shared_evidence}
\end{figure*}

We then compared perceptual quality and decoding speed across 50, 3 and 1 denoising steps (Table~\ref{tab:denoising_steps}). Although 50-step denoising performs more iterative refinement, the absence of end-to-end joint fine-tuning limits its pixel-domain perceptual quality while incurring high decoding overhead. In contrast, with pixel-domain supervision, 1-step and 3-step denoising achieved higher perceptual quality and temporal consistency at much faster decoding speeds. Moreover, 1-step denoising yielded metrics comparable to those of 3-step denoising, and we therefore adopt 1-step denoising to balance reconstruction fidelity and decoding efficiency.

\subsection*{Receiver computational cost}

We compared the receiver cost of video understanding from compressed spatial-anchor features and from decoded RGB frames on Video-MME Short. In Table~\ref{tab:task_access_cost}, skipping RGB anchor decoding substantially reduced receiver inference time and peak GPU memory while preserving understanding accuracy.

\begin{table}[!htb]
\centering\footnotesize
\setlength{\tabcolsep}{3pt}
\renewcommand{\arraystretch}{1.2}
\begin{tabular*}{\columnwidth}{@{\extracolsep{\fill}}lccc@{}}
\toprule
\addlinespace[1pt]
Input & {\renewcommand{\arraystretch}{0.95}\begin{tabular}[c]{@{}c@{}}Avg.\ acc.\\(\%)\end{tabular}} & {\renewcommand{\arraystretch}{0.95}\begin{tabular}[c]{@{}c@{}}Mean time per\\anchor (ms)\end{tabular}} & {\renewcommand{\arraystretch}{0.95}\begin{tabular}[c]{@{}c@{}}Peak mem.\\(GiB)\end{tabular}} \\
\addlinespace[1pt]
\midrule
Decoded RGB & 82.13 & 215.0 & 39.77 \\
\textbf{Compressed features (ours)} & \textbf{82.47} & \phantom{0}\textbf{63.8} & \textbf{33.38} \\
\bottomrule
\end{tabular*}
\caption{\textbf{Computational cost of video understanding on Video-MME Short.} Mean accuracy, mean inference time per anchor and peak GPU memory are measured across bitrates.}
\label{tab:task_access_cost}
\end{table}

\section*{Discussion}
Even at very low bitrates, the features learned for video reconstruction support a wide range of video understanding tasks. We adapted a vision--language model without changing the pretrained image codec. Its accuracy approached that of the original model on uncompressed frames (Figure~\ref{fig:understanding_main}). \mbox{Experiments} with dashcam footage showed that the same spatial anchors that enabled the model to identify the type of accident also guided reconstruction of the scene (Figure~\ref{fig:vru_joint}). These results suggest that a visual representation learned for human viewing can support tasks beyond those for which it was originally designed.

We currently use spatiotemporal tokens only for reconstruction. Because they describe changes between successive spatial anchors, these tokens could also help the vision--language model distinguish subtle actions, track complex movements and reason about how events unfold over time.

Video understanding could, in turn, guide transmission and reconstruction~\cite{an2026aiflow,shao2026aiflow}. A system could identify the events, time intervals and image regions most relevant to a user's question and allocate bandwidth and computing resources accordingly~\cite{fan2025trinity,chen2026gentrans}. In a large video archive, for example, a model could search compressed representations directly and select relevant clips for high-quality reconstruction. Retaining the full compressed records would allow users to revisit the same footage as new questions arise.

A video recording can outlast several generations of artificial intelligence models. In our framework, the models that interpret and reconstruct video at the receiver can evolve partly independently of the encoder. Adapting new vision--language models and generative models to existing compressed representations could improve both reasoning about recorded events and the quality of reconstructed video without the need to capture or encode the footage again. An important challenge for the long-term preservation of video is to design representations that remain useful across different model architectures and generations~\cite{yuan2025informationcapacity,song2025familial,lu2025collaboration}.

\begin{figure*}[!t]
  \centering
  \includegraphics[width=\linewidth]{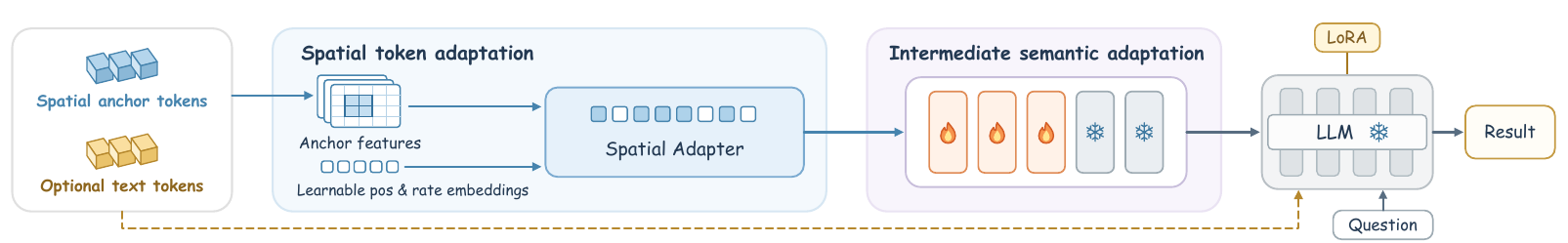}
  \caption{\textbf{Video understanding via compressed-feature adaptation.} A spatial adapter combines anchor features with position and rate embeddings to form patch tokens for the vision encoder. Using the resulting visual tokens and optional text, the LLM answers questions directly without RGB synthesis.}
  \label{fig:direct_understanding_path}
\end{figure*}

The ability to revisit existing recordings could be particularly valuable for long-term scientific observations. To study the distribution of marine debris and its effects on marine life, researchers at the Monterey Bay Aquarium Research Institute used approximately 18,000 hours of deep-sea video and accompanying annotations collected over 22 years~\cite{schlining2013debris}. As scientific questions evolve, earlier observations can offer new insights. By reducing the costs of storing, transmitting and analyzing video, a unified compression framework could help researchers monitor ecosystems, study climate change and assess conservation efforts over larger areas and longer periods.

Combining generative video compression with machine understanding also poses challenges. Reconstructed details may differ from the original scene. Even highly compressed features may reveal sensitive information about individuals, their activities and their surroundings. Future work should assess how faithfully reconstructed videos depict the original scene and how reliably machines interpret events. Protecting sensitive information in the compressed features themselves will be equally important.

For decades, advances in video compression have lowered the cost of recording and sharing what we see. The long-term value of a visual representation may also depend on how well it supports future models, tasks and scientific discoveries. As artificial intelligence advances, we may continue to learn from footage encoded only once. The visual records we create today could then help answer questions we have yet to ask.

\section*{Methods}
\subsection*{Unified video representation}
As illustrated in Figure~\ref{fig:overview_shared_evidence}, we present a unified video compression framework that supports both multimodal understanding and human visual perception through a shared video token stream. Rather than maintaining separate task-specific representations, our framework decomposes a source video $V$ into shared spatial anchors, compact spatiotemporal tokens and optional text tokens. The spatial anchors capture scene appearance and spatial structure as a common foundation for semantic inference and visual reconstruction, whereas the spatiotemporal tokens model inter-anchor temporal dynamics and the optional text tokens retain fine-grained textual cues vulnerable to compression at ultra-low bitrates. Respective encoding modules compress these three components into the spatial-anchor bitstream $\mathcal{B}_{v}$, the spatiotemporal-token bitstream $\mathcal{B}_{t}$ and the optional text bitstream $\mathcal{B}_{s}$ for transmission.

At the receiver, for multimodal understanding, semantic reasoning operates directly on intermediate anchor features from $\mathcal{B}_{v}$ together with the optional text tokens from $\mathcal{B}_{s}$ without RGB image synthesis. For video reconstruction, the spatiotemporal tokens from $\mathcal{B}_{t}$ supplement the spatial anchors with motion information to synthesize continuous video.

\paragraph{Spatial anchors.}
We sample frames at uniform temporal intervals from the source video to form the spatial-anchor set $\mathcal{K}$. A pretrained image codec~\cite{xue2025onedc} compresses each anchor $k\in\mathcal{K}$ into main and hyperprior latents, which are entropy-coded into $\mathcal{B}_{v}$. At the receiver, the entropy-decoded latents $\hat y_k$ and $\hat z_k$ pass through the spatial decoder to yield an intermediate feature map
\begin{equation}
H_v^k=D_{\mathrm{spatial}}\!\left(
\hat y_k,A_{\mathrm{sem}}\!\left(h_{\mathrm{dec}}(\hat z_k)\right)\right),
\label{eq:shared_spatial_feature}
\end{equation}
where $h_{\mathrm{dec}}$ decodes the hyperprior and $A_{\mathrm{sem}}$ forms its conditioning representation. For multimodal understanding, we feed $H_v^k$ directly to the semantic interface without RGB image synthesis. For video reconstruction, the image codec continues decoding to synthesize the anchor frame $\hat I_k$.

\begin{figure*}[!t]
  \centering
  \includegraphics[width=\linewidth]{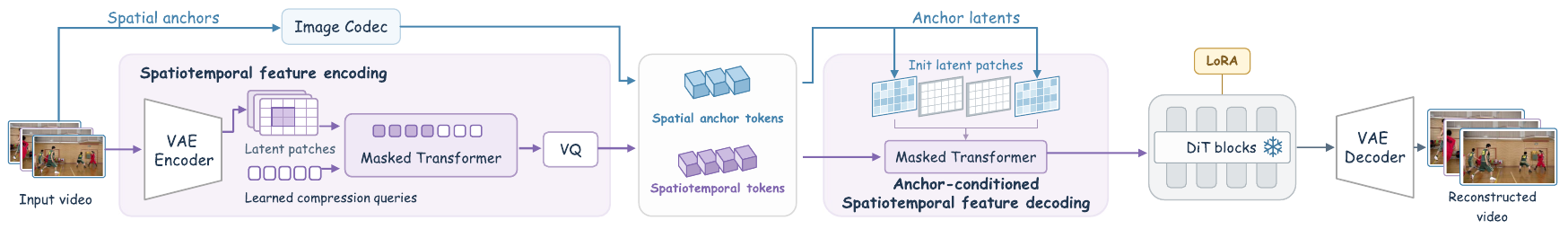}
  \caption{\textbf{Anchor-guided video reconstruction.} A masked transformer encodes each segment as spatiotemporal tokens. Decoded anchors guide token expansion. A diffusion transformer predicts the video latents in one step, and the VAE decoder converts them into frames.}
  \label{fig:anchor_guided_reconstruction}
\end{figure*}

\paragraph{Spatiotemporal tokens.}
As shown in Figure~\ref{fig:anchor_guided_reconstruction}, for each video segment $V_g$ between consecutive anchors, a pretrained video variational autoencoder (VAE)~\cite{wan2025,wan2025wan22} produces a dense 3D latent grid $Z_g$ that retains substantial spatiotemporal redundancy. To distill $Z_g$ into a compact representation of temporal dynamics, a masked-transformer encoder $E_{\mathrm{tok}}$ aggregates the 3D latent grid through $N$ learnable compression queries~\cite{li2026adaptok}, and a vector quantizer~\cite{vandenoord2017vqvae} $Q$ discretizes the resulting representations over a shared $K$-entry codebook as
\begin{equation}
\mathbf{i}_g=Q\!\left(E_{\mathrm{tok}}(Z_g)\right),
\qquad \mathbf{i}_g\in\{0,\ldots,K-1\}^{N}.
\label{eq:temporal_tokenization}
\end{equation}
The resulting discrete token indices $\mathbf{i}_g$ are packed into $\mathcal{B}_{t}$.

\paragraph{Text tokens.}
Compression at ultra-low bitrates often severely degrades high-frequency character details and obscures fine-grained scene text that is critical for multimodal understanding~\cite{singh2019textvqa}. We extract scene text from the source anchors using optical character recognition, merge identical strings across anchors together with their timestamps and bounding regions, and pack them into $\mathcal{B}_{s}$. At the receiver, the decoded text from $\mathcal{B}_{s}$ is fed into the vision--language model together with the visual tokens for multimodal understanding.

\subsection*{Video understanding via compressed-feature adaptation}
Pretrained vision--language models~\cite{qwen2026qwen35} take RGB images as input, whereas the intermediate anchor features $H_v^k$ are learned for reconstruction and do not match the input dimensions or feature distribution of the pretrained vision encoder. As illustrated in Figure~\ref{fig:direct_understanding_path}, we bridge this gap through progressive spatial and semantic adaptation, mapping $H_v^k$ directly into visual tokens compatible with the pretrained model.

\paragraph{Spatial token adaptation.}
Mapping $H_v^k$ into the vision encoder requires aligning its spatial resolution and channel dimension with the patch-token space while adapting to compression distortions that vary across bitrates. Accordingly, a spatial adapter $f_\theta$ aggregates local spatial context from the normalized anchor feature map $\bar H_v^k$ and projects it into patch tokens as
\begin{equation}
X=f_\theta(\bar H_v^k)+E_p+E_r(\lambda)\mathpunct{.}
\label{eq:spatial_adapter}
\end{equation}
Here, $E_p$ is a learnable position embedding that encodes spatial coordinates, and $E_r(\lambda)$ is a learnable rate embedding conditioned on the compression parameter $\lambda$ to enable a single model to operate across bitrates.

\paragraph{Intermediate semantic adaptation.}
Even after aligning feature dimensions and token layout, reconstruction-oriented compressed features still differ fundamentally from the representation domain of the pretrained vision encoder. Fine-tuning the entire vision encoder to bridge this domain gap would increase training cost and risk degrading its pretrained alignment with the LLM. We therefore fine-tune only the first $d$ visual layers $A_\theta$ ($d=18$) while keeping the remaining deeper layers and token merger $F$ frozen to obtain
\begin{equation}
\hat H=A_\theta(X),\qquad \hat M=F(\hat H),
\label{eq:visual_prefix_adapter}
\end{equation}
where $\hat H$ and $\hat M$ denote the intermediate features and final visual tokens, respectively. Across sampled anchors, the visual tokens $\hat M$ are ordered chronologically and fed into the LLM alongside the optional text tokens from $\mathcal{B}_{s}$ and the question.

\paragraph{Feature alignment and task adaptation.}
We adopt a two-stage training strategy. First, we align $\hat H$ and $\hat M$ at the feature level using the frozen pretrained vision encoder as a teacher. Rather than using uncompressed frames whose fine details are already lost in $\mathcal{B}_{v}$, we feed the decoded anchor frame $\hat I$ from the same bitstream into the frozen teacher to extract target features $H_T$ at layer $d$ and visual tokens $M_T$ after the merger, minimizing
\begin{equation}
\mathcal L_a=\mathbb E\bigl[\ell(\hat H,H_T)+\ell(\hat M,M_T)\bigr].
\label{eq:understanding_objective}
\end{equation}
Here, $\ell(\cdot,\cdot)$ combines normalized mean squared error and cosine distance to update $f_\theta$, $E_p$, $E_r$ and $A_\theta$. Second, we jointly fine-tune the spatial adapter and trainable visual layers together with low-rank adaptation (LoRA)~\cite{hu2022lora} weights in the LLM using description distillation and question-answering supervision while keeping the base LLM frozen. The teacher is used only during training and omitted at inference.

\subsection*{Generative video reconstruction}
As illustrated in Figure~\ref{fig:anchor_guided_reconstruction}, to reconstruct an $L$-frame video segment $V_g=\{I_\tau\}_{\tau=1}^{L}$ at the receiver, we decode its start and end anchors from $\mathcal{B}_{v}$ into frames $\hat I^{\mathrm s}$ and $\hat I^{\mathrm e}$ and map them via the video VAE encoder~\cite{wan2025} into anchor latents $z^{\mathrm s}$ and $z^{\mathrm e}$. Guided by $z^{\mathrm s}$ and $z^{\mathrm e}$, an anchor-conditioned masked-transformer decoder expands the discrete spatiotemporal tokens $\mathbf{i}_g$ from $\mathcal{B}_{t}$ into decoded segment latents $\tilde Z$. A diffusion transformer (DiT)~\cite{wan2025} then refines $\tilde Z$ in a single step to predict $\hat Z$, which a VAE decoder~\cite{gu2026lightvae} maps into the reconstructed frames $\{\hat I_\tau\}_{\tau=1}^{L}$.

\paragraph{Anchor-conditioned spatiotemporal feature decoding.}
Standalone discrete video tokenizers reconstruct clips solely from compact token sequences~\cite{wang2025larp,li2026adaptok,xiong2026evatok,ye2026infotok}, forcing limited token capacity to recover both static scene appearance and temporal motion from scratch at ultra-low bitrates. In contrast, we initialize the first and last temporal slots of the latent patches with the anchor latents $z^{\mathrm s}$ and $z^{\mathrm e}$, supplying scene appearance at both ends so that the spatiotemporal tokens concentrate on inter-anchor dynamics. We concatenate the initialized latent patches with the quantized spatiotemporal tokens and feed them into the masked-transformer decoder. Whereas standard temporal causal attention exposes only $z^{\mathrm s}$ to subsequent slots, we extend the attention mask so that all intermediate temporal slots also attend to the final slot containing $z^{\mathrm e}$. Both anchors therefore jointly guide intermediate feature reconstruction to produce the decoded segment latents $\tilde Z$.

\paragraph{Single-step generative latent refinement.}
We refine the decoded segment latents $\tilde Z$ through the pretrained diffusion model to recover spatial structures and high-frequency visual textures smoothed by coarse vector quantization at ultra-low bitrates. In our flow-matching formulation, the DiT takes a latent state at diffusion timestep $t$ channel-concatenated with the conditioning latents $\tilde Z$ to predict a velocity field $v$. For single-step refinement at a fixed intermediate timestep with step size $s$, we initialize the input latent state directly as $(1-s)\tilde Z$ without adding noise to match the expected signal scale and obtain the refined segment latents $\hat Z=(1-s)\tilde Z-s\,v$ in a single forward pass. During this forward pass, we append the anchor latents $z^{\mathrm s}$ and $z^{\mathrm e}$ as reference tokens assigned a timestep of zero and the start and end temporal position embeddings, enabling all segment tokens to attend to them through self-attention before the reference tokens are discarded. Finally, the VAE decoder maps $\hat Z$ into the reconstructed frames $\{\hat I_\tau\}_{\tau=1}^{L}$.

\paragraph{Training scheme.}
We adopt a three-stage progressive training scheme. In the first stage, we pretrain the spatiotemporal tokenizer on source anchors with the frozen video VAE encoder to establish a reliable foundation for latent reconstruction, minimizing
\begin{equation}
\mathcal L_{\mathrm{S1}}=\mathbb E\bigl[\|\tilde Z-Z\|_2^2+\beta_{\mathrm{vq}}\mathcal L_{\mathrm{vq}}\bigr],
\label{eq:stage1_objective}
\end{equation}
where $Z$ denotes the target video VAE latents, $\|\cdot\|_2^2$ denotes the mean squared error, and $\mathcal L_{\mathrm{vq}}$ is the vector-quantization regularizer weighted by $\beta_{\mathrm{vq}}$. In the second stage, we adapt the frozen DiT with LoRA~\cite{hu2022lora} to condition on $\tilde Z$ and the anchor latents. For a sampled diffusion timestep $t$ with noise scale $\sigma_t$ and noise perturbation $\epsilon$, we form the interpolated latent state $Z_t=(1-\sigma_t)Z+\sigma_t\epsilon$ and jointly optimize the adapted DiT parameters and the spatiotemporal tokenizer via
\begin{equation}
\mathcal L_{\mathrm{S2}}=\mathbb E\bigl[\|v-(\epsilon-Z)\|_2^2+\gamma\|\tilde Z-Z\|_2^2+\beta_{\mathrm{vq}}\mathcal L_{\mathrm{vq}}\bigr],
\label{eq:stage2_objective}
\end{equation}
where $v$ is the DiT velocity prediction and $\gamma$ weights the latent reconstruction term.

In the third stage, using anchors decoded from $\mathcal{B}_{v}$ across bitrates, we fine-tune the spatiotemporal tokenizer, DiT LoRA and VAE decoder end-to-end in the pixel domain via a single noise-free forward pass, minimizing
\begin{equation}
\mathcal L_{\mathrm{S3}}=\mathbb E\bigl[\beta_1\mathcal L_1+\beta_p\mathcal L_p
+\beta_s\mathcal L_s+\beta_\Delta\mathcal L_\Delta+\beta_{\mathrm{vq}}\mathcal L_{\mathrm{vq}}\bigr],
\label{eq:reconstruction_objective}
\end{equation}
where $\mathcal L_1$, $\mathcal L_p$~\cite{zhang2018lpips} and $\mathcal L_s$~\cite{ding2022dists} denote the pixel $\ell_1$, LPIPS and DISTS losses, $\mathcal L_\Delta$ measures the $\ell_1$ error of consecutive frame differences for temporal consistency, and $\beta_1,\beta_p,\beta_s,\beta_\Delta,\beta_{\mathrm{vq}}$ are fixed weights. All other components remain frozen.

\section*{Data availability}
All benchmark datasets evaluated in this study are publicly available from the sources cited in Results.

\section*{Code availability}
Custom code used in this study is available from the corresponding author upon reasonable request.

\bibliography{ref}
\end{document}